\PassOptionsToPackage{pagebackref,breaklinks}{hyperref}
\documentclass[]{fairmeta}

\newcommand{\methodname}{RoLT}

\usepackage[table]{xcolor} 
\usepackage{booktabs}
\usepackage{multirow}       
\usepackage{graphicx}       

\usepackage{booktabs}
\usepackage{tabularx}

\usepackage{xcolor}
\usepackage[most]{tcolorbox}

\definecolor{findcolor}{RGB}{40,90,160}

\newtcolorbox[auto counter]{finding}[1][]{
  enhanced, breakable,
  colback=findcolor!5, colframe=findcolor,
  boxrule=0pt, leftrule=2pt, arc=0pt, outer arc=0pt,
  left=5pt, right=5pt, top=3pt, bottom=3pt,
  before skip=3pt, after skip=6pt,
  fontupper=\small,
  before upper={\textbf{\color{findcolor}Finding~\thetcbcounter:}\ },
  #1
}

\title{\methodname: Robot Learning with Text}

\author[1,*]{Zhipeng Cai}
\author[1]{Shugao Ma}
\author[1]{Xitong Yang}
\author[1]{Beibei Liu}
\author[1]{Sizhe An}
\author[1]{Robert Wang}
\author[1]{Jakob Julian Engel}

\contribution[1]{Meta}
\contribution[*]{Project Lead}

\abstract{Language models achieve impressive general intelligence leveraging universal text  supervisions and large scale training. However, direct robot learning with text is still considered sub-optimal. State-of-the-art (SOTA) relies on vision language action models (VLAs) with extra architectures/losses not compatible with standard vision language model (VLM) training. This work rethinks the necessity of VLAs and proposes \methodname, a surprisingly simple and strong method for robot learning with text. We reveal two bottlenecks for text-based approaches: 1) Model task-irrelevant details with text hurts performance. 2) Consume single time-step inputs is sub-optimal. \methodname\ solves them by: 1) Predicting sparse Ramer–Douglas–Peucker actions. 2) Using 2 time-step visual inputs. With standard VLM training, \methodname\ achieves 99.1\%, 88.9\% and 61.0\% success rates on LIBERO, RoboTwin 2.0 and RoboCasa-GR1, outperforming SOTA VLAs with similar or more training budgets. Leveraging standard LLM acceleration techniques and a simple plan-while-execute strategy, \methodname\ fully removes robot idle time, achieving max control rates (15-20Hz) on all three benchmarks. 
}

\date{\today}
\correspondence{Zhipeng Cai at \email{czptc2h@gmail.com}}

\metadata[Code]{\url{https://github.com/facebookresearch/RoLT}}

\begin{document}

\maketitle

\begin{figure}[!htb]
  \centering
  \begin{subfigure}[t]{0.48\linewidth}
    \vspace{0pt}
    \centering
    \includegraphics[width=\linewidth]{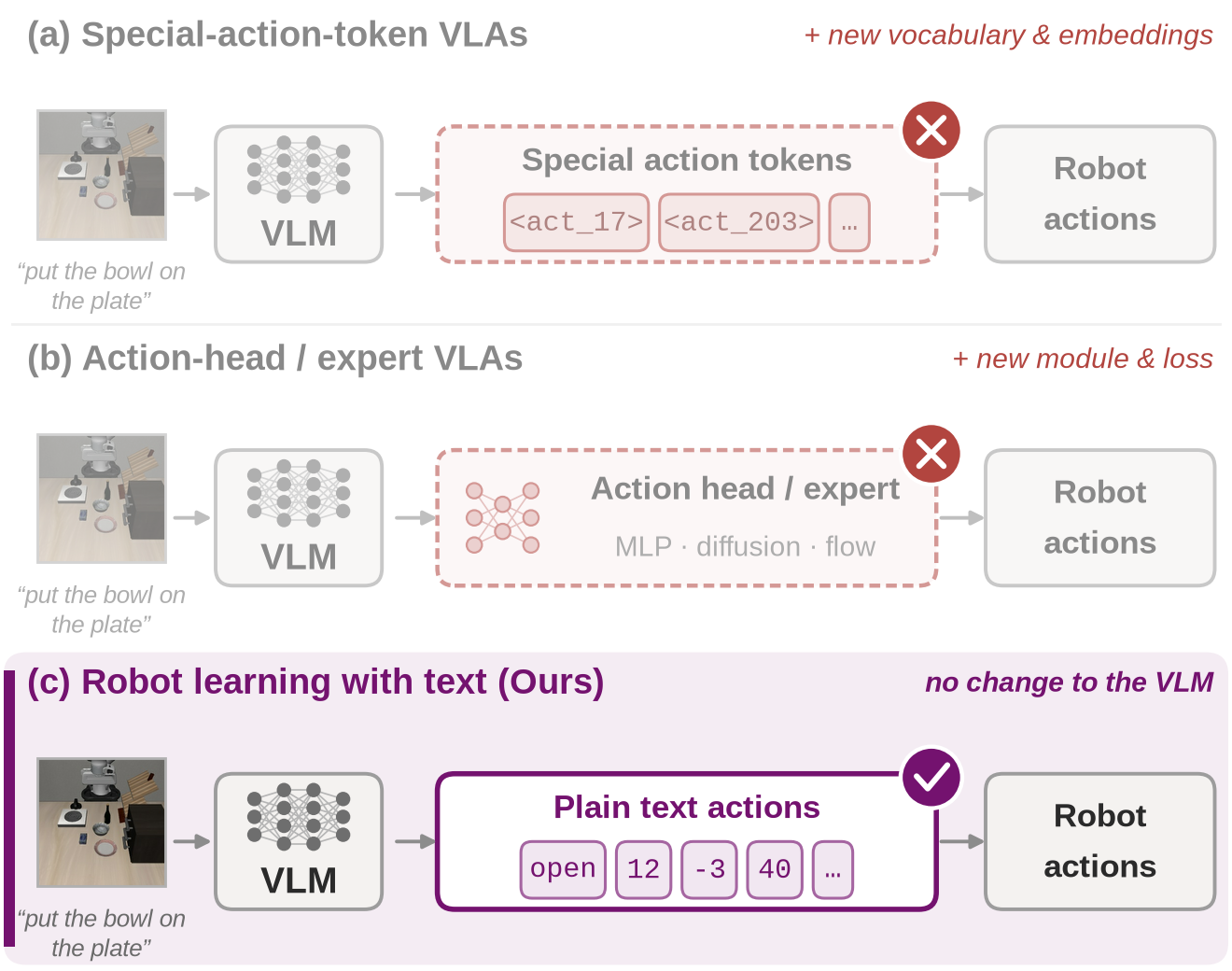}
    \caption{RoLT vs VLA designs.}
    \label{fig:teaser_a}
  \end{subfigure}\hfill%
  \begin{subfigure}[t]{0.48\linewidth}
    \vspace{0pt}
    \centering
    \includegraphics[width=\linewidth]{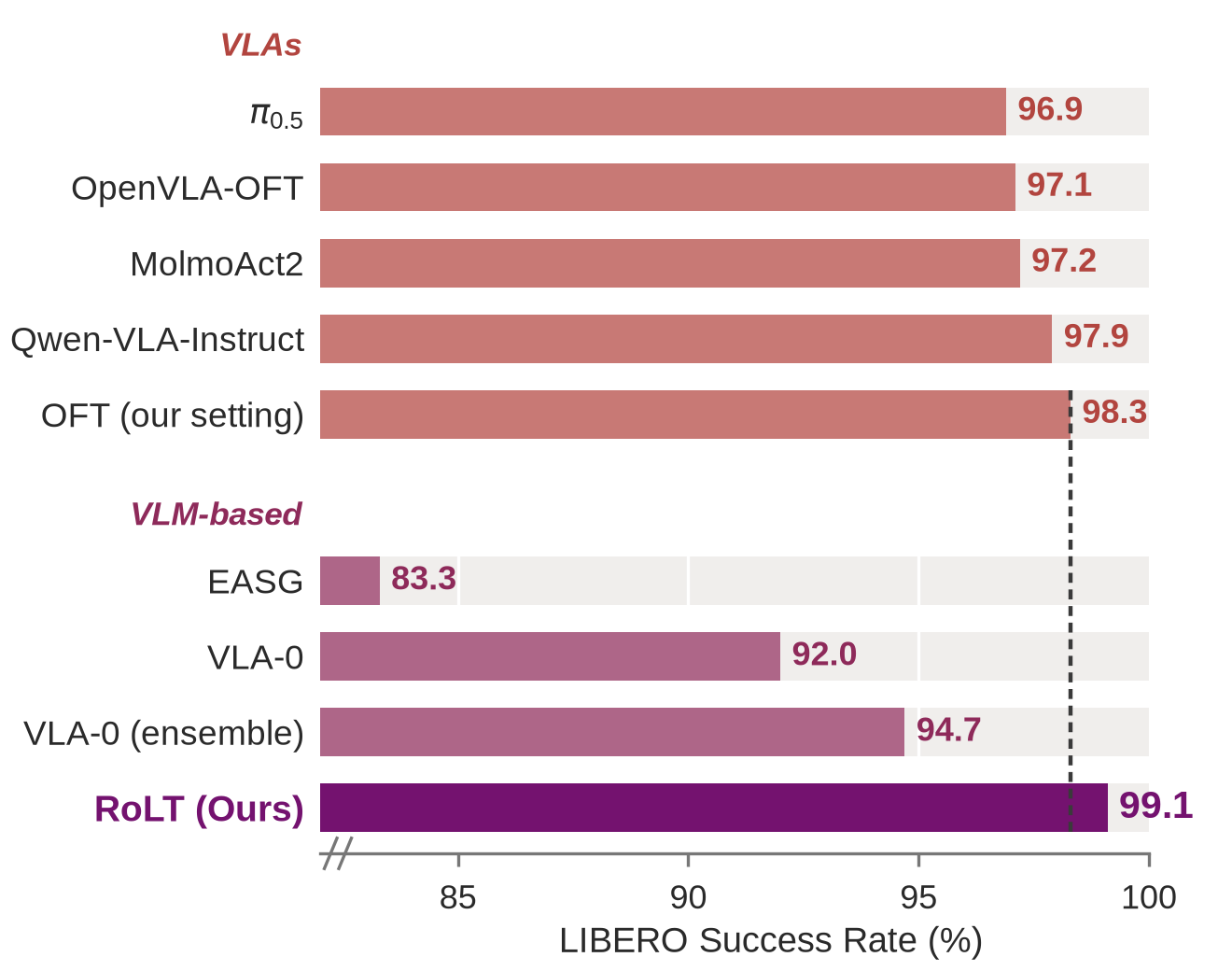}
    \caption{\methodname\ vs other VLMs/VLAs on LIBERO.}
    \label{fig:teaser_b}
  \end{subfigure}

  \caption{\textbf{Robot Learning with Text (\methodname).}
    (a) \methodname\ learns to predict robot actions as plain text using
    standard VLMs. No complex VLA designs such as special action tokens
    or action heads are required.
    (b) Existing VLM approaches require complex data/label augmentations
    and ensemble predictions yet still under-perform VLAs.
    \methodname\ removes all these complexities and out-performs SOTA VLAs
    with the same backbone, training data and inputs (OFT (our setting)).}
  \label{fig:teaser}
\end{figure}

\section{Introduction}
\label{sec:intro}

Vision Language Models (VLMs) use text as the unified interface to learn various tasks. Such unification simplfies both training and inference, and enables effective data scaling to achieve impressive zero-shot generalization. However, robot learning with text is still considered sub-optimal. Vision Language Action Models (VLAs) where complex action-specific designs such as special action tokens~\citep{pertsch2025fast}, decoders~\citep{kim2025fine} and experts~\citep{intelligence2025pi_} are considered more effective to achieve state-of-the-art (SOTA). This requires not only extra design efforts but also makes robot learning separate stages from standard VLM mix-data training, which is much less efficient and scalable. 

Though recent close-sourced models~\citep{openai2026gpt6astra} show impressive system-two capabilities in robotics, their speed is highly limited due to complex reasoning/tool-calling chains. And their behavior cannot be reproduced in open-source models due to massive scale models and unknown data/training recipe. Therefore, VLA-style system-one models are still essential for real-time control with cost constraints. This work focuses on simple and scalable ways to train system-one robot policies, which is orthogonal to agentic approaches. 

Existing works favor VLAs over text + VLMs mainly because of two claimed reasons~\citep{kim2025fine}: 1) Discrete (text) tokens struggle to model fine-grained action details, making VLAs with continuous action representations more accurate. 2) The autoregressive nature of VLMs limits their speed, making real-time control hard to achieve. 

However, recent works have shown a clear trend that standard VLMs can understand fine-grained 2D~\citep{jiang2026detect} and 3D~\citep{cai2025depthlm, cai2026vlm3}, out-performing expert models~\citep{liu2024grounding, metric3d} with complex task-specific designs. Meanwhile, the advancement of LLM inference technologies~\citep{kwon2025vllm, gloeckle2024better} provides simple and standard ways to accelerate VLMs by orders of magnitudes.

Inspired by these observations, we revisit robot learning with text, and reveal 3 interesting findings: 1) Represent actions with special tokens under-perform normal text tokens with corresponding semantics obtained from large scale pre-training. 2) Model task-irrelevant action details with text representation + cross entropy hurts performance. 3) Consume single time-step visual inputs is sub-optimal.

We propose \emph{\methodname}, a surprisingly simple method that solves these issues. \methodname\ enables \emph{standard VLMs} to \emph{surpass SOTA VLA accuracy} and achieve real-time speed with \emph{zero robot idle time}. \methodname\ directly outputs robot actions as \emph{plain text}. Instead of predicting dense per-chunk actions, \methodname\ learns to predict \emph{sparse actions} using the Ramer–Douglas–Peucker (RDP) representation~\citep{douglas1973algorithms}. Intuitively, RDP approximates a trajectory with sparse points and linear interpolations between them. A guaranteed error bound is applied to decide the sparsity. RDP effectively removes task irrelevant details in dense action labels and shortens the output sequence length by 5x+. This significantly improves both the accuracy and speed. Instead of using single time-step input, 2 time-step visual inputs are used to further improve the accuracy.

Compared to previous/concurrent VLM-based approaches, \methodname\ does not rely on complex data/label augmentations~\citep{goyal2025vla, yi2026vlms}, action ensembling~\citep{goyal2025vla}, special action tokens~\citep{kim2024openvla}, complex harness~\citep{chen2026show} or large close sourced models with complex agentic frameworks~\citep{openai2026gpt6astra}. 

With standard VLM and text supervision, \methodname\ achieves 99.1\%, 88.9\% and 61.0\% success rates respectively on LIBERO, RoboTwin 2.0 and RoboCasa-GR1, out-performing SOTA VLAs~\citep{community2026starvla} with similar or more training budgets. \methodname\ also achieves real-time max control rates (15-20Hz) on all 3 datasets with a simple plan-while-execute strategy and standard inference acceleration techniques~\citep{kwon2025vllm, gloeckle2024better}. 

Though this is only an initial exploration, we believe RoLT provides a clear signal that \emph{1) robot learning is much simpler than we think, 2) robot action is not a special modality beyond the reach of text representations, and 3) robot learning does not need to be a separate process from standard VLM training}. We hope \methodname\ can encourage the community to re-think what is (not) necessary robot learning. 

\section{Related Work}
\label{sec:related}

\noindent\textbf{Robot Learning with Action Experts.} SOTA VLAs often use continuous action representations and extra action heads/experts for robot learning. OpenVLA-OFT~\citep{kim2025oft} applies MLP-style action head and query tokens for parallel action decoding. An L1 regression loss is used for model training. Diffusion and flow-matching heads have also been explored in recent works~\citep{black2024pi_0,liu2025rdt,intelligence2025pi_}. StarVLA~\citep{community2026starvla} systematically compares differnet head designs under the same setting, showing that diffusion heads do not outperform simple OFT head. Action head based VLAs so far still outperform VLM approches~\citep{kim2024openvla, goyal2025vla}, achieving higher accuracy and real-time speed. 

\noindent\textbf{Robot Learning with Special Action Tokens.} Early VLAs have also explored special action tokens. RT series~\citep{brohan2022rt, brohan2023rt} pioneer such design. 256 tokens in the VLM vocabulary are reserved to represent the discrete action space. OpenVLA~\citep{kim2024openvla} further proposes a 2 stage pre-training and finetuning strategy where open source large scale datasets~\citep{o2024open} consisting of different scenes and robots are used in pre-training, with the finetuning stage focusing on the downstream robot and tasks. The FAST tokenizer~\citep{pertsch2025fast} leverage discrete cosine transform to produce a highly compressed action token space, making training faster and more accurate. Recent works~\citep{community2026starvla,kim2025oft} show that using discrete action tokens often under-performs VLAs with action experts and continuous action representations. 

\noindent\textbf{Robot Learning with Text.} Recent works have also explored the use of plain text + standard VLMs for robot learning. VLA-0~\citep{goyal2025vla} applies image tiling, action string masking, image jitter to the inputs. And needs ensembled action predictions with re-planning on every action step to maximize the accuracy. Concurrent works~\citep{yi2026vlms} also proposes to render action coordinates on wrist cameras and use RGB-D inputs during inference. Though they show promising learning capabilities, the accuracy under the same training data is still behind VLAs with continuous action representations~\citep{community2026starvla}. In this work, we revisit the basics of text-based robot learning, and found that these complex data/label augmentations are not necessary to achieve SOTA. We show that filtering task-irrelevant details with sparse action representations and adding multi-step inputs are the 2 keys towards SOTA accuracy and real-time speed. 

\noindent\textbf{Agentic Robot Policies.} Agentic robot policies have achieved impressive system-two style capabilities recently. Instead of directly outputting robot actions, they rely on agentic reasoning, coding and tool calling to manipulate robots. The key advantage of such approaches is generalization. Without finetuning on robot action data, several works~\citep{chen2026agentic, yang2026astranomy} have shown the ability of massive scale, close-sourced frontier models to operate robots in a zero-shot manner. However, how to train a model to achieve such ability remains unknown, and these approaches have limited practicality due to highly limited speed.
\section{Method}~\label{sec:method}
\begin{figure*}[t]
    \centering
    \includegraphics[width=\linewidth]{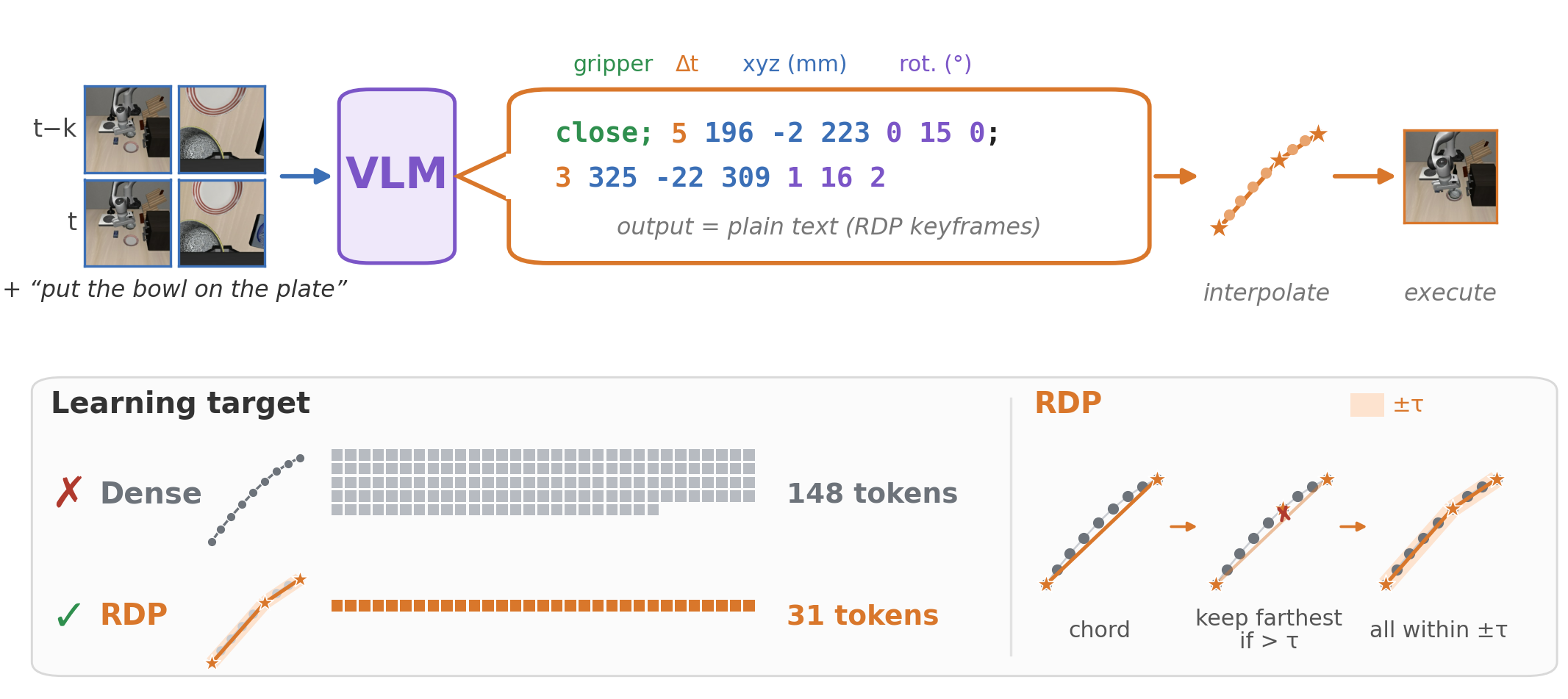}
    \caption{\textbf{\methodname\ pipeline.} Given the input images and the task prompt, \methodname\ simply trains a standard VLM to predict robot actions as plain text. Instead of predicting dense actions, \methodname\ represents actions as sparse Ramer--Douglas--Peucker points, which not only simplifies learning by filtering task-irrelevant details, but also significantly reduces the output length.}
    \label{fig:pipeline}
\end{figure*}
As shown in Fig.~\ref{fig:pipeline}, \methodname\ performs robot learning with text outputs and standard VLMs. It is trained with standard SFT, i.e., text supervisions and cross entropy --- fully compatible with VLM mix-data training. Given the input images and prompts, \methodname\ directly outputs text as robot actions. The key innovation of \methodname\ is to predict sparse \emph{Ramer–Douglas–Peucker (RDP)}~\citep{ramer1972iterative} actions, which not only removes task irrelevant action details, but also reduces the output length significantly. Combining with 2 time-step visual inputs, \methodname\ out-performs SOTA VLAs with similar or more training budgets. Leveraging standard LLM inference acceleration techniques and a simple plan-while-execute strategy, \methodname\ fully removes the robot idle time during action planning, achieving the max control rate (15-20Hz) across multiple datasets and embodiments. 

\subsection{Ramer--Douglas--Peucker Action}~\label{sec:action_format}
Robot actions can be formatted as an N dimensional vector $\mathcal{A}_t$ at each time step. Most of the dimensions are continuous values, e.g. rotations/translations, while some can be binary, e.g., gripper open/close. 

Rather than using special tokens~\citep{kim2024openvla} or fixed number of bins~\citep{goyal2025vla}, \methodname\ outputs the command text with corresponding meaning, such as rotation in degrees, translation in mm, word "open/close". Interestingly, such simple format makes integer outputs sufficient for continuous controls. To minimize the output length, we use ``=" to replace the full command if it remains the same between consecutive steps, e.g., when the robot (part) stays still. As shown later in Sec.~\ref{sec:exp}, such simple approach works for various robots and command types, such as end-effector poses and joint angles. 

Existing VLM-based approaches~\citep{goyal2025vla, kim2024openvla} have both limited accuracy and efficiency. We argue that both limitations are largely due to predicting dense actions. For accuracy, as shown later in Fig.~\ref{fig:RDP_example}, robot training data contain action details not relevant to the task success, such as small action jitters, the exact location of intermediate points between key actions. As shown later in Sec.~\ref{sec:analysis}, modeling such task-irrelevant details with text and cross entropy has a strong negative impact to the model accuracy, since small change in the trajectory can significantly change the probability of some digits in the predictions. We conjecture that this is also a reason why previous approaches~\citep{goyal2025vla} can use action ensembling to improve accuracy. For efficiency, predicting dense actions as text makes the output sequence extremely long, limiting the speed of autoregressive VLMs. 

\methodname\ solves these issues by representing action trajectories as \emph{sparse key points with linear interpolation}. Specifically, given a chunk of K dense action steps, we apply Ramer--Douglas--Peucker (RDP) method~\citep{ramer1972iterative} to reduce K to K' $<<$ K where the value of K' for each action chunk is determined by a pre-defined error bound $\tau$ (the unit depends on the action space). Intuitively, $\tau$ guarantees that the trajectory generated by linearly interpolating the K' key points will stay within $\tau$ distance to the original K dense points. 

As shown in bottom right of Fig.~\ref{fig:pipeline}, RDP starts by adding the K-th point in each chunk as the key point. And then iterate over other K-1 points from the start. A point is only kept as the key point when it has $>\tau$ distance from the line formed between the previous key point (or the origin) and the K-th point. For an action with binary status change such as gripper close/open, we simply add it as the key point to ensure operation precision. 

A sample action format on LIBERO is shown in Fig.~\ref{fig:pipeline}. For each of the K' key point, there is an optional binary status change such as gripper open/close, and multiple numbers where $\Delta t$ is the number of (dense) steps after the previous key point. Other numbers are the corresponding actions such as rotations or translations. As shown later in Sec~\ref{sec:analysis}, the sparse RDP action representation can significantly improve the accuracy, while reduce the output length by over 5x.

\noindent\textbf{Two time-step Visual Inputs.} Compared to previous VLAs/VLMs, \methodname\ does not require special action tokens/heads~\citep{community2026starvla}, complex data/label augmentations~\citep{goyal2025vla, yi2026vlms}, or RGB-D inputs~\citep{yi2026vlms}. As shown in Sec.~\ref{sec:analysis}, adding complex data/label augmentations empirically does not improve model accuracy. One simple approach we do find useful is to add extra frames from historical time steps. For simplicity, we use 2 time-step visual inputs in \methodname, and leave the investigations on more complex approaches as interesting future works. 

\begin{figure}[t]
\centering
    \includegraphics[width=.6\linewidth]{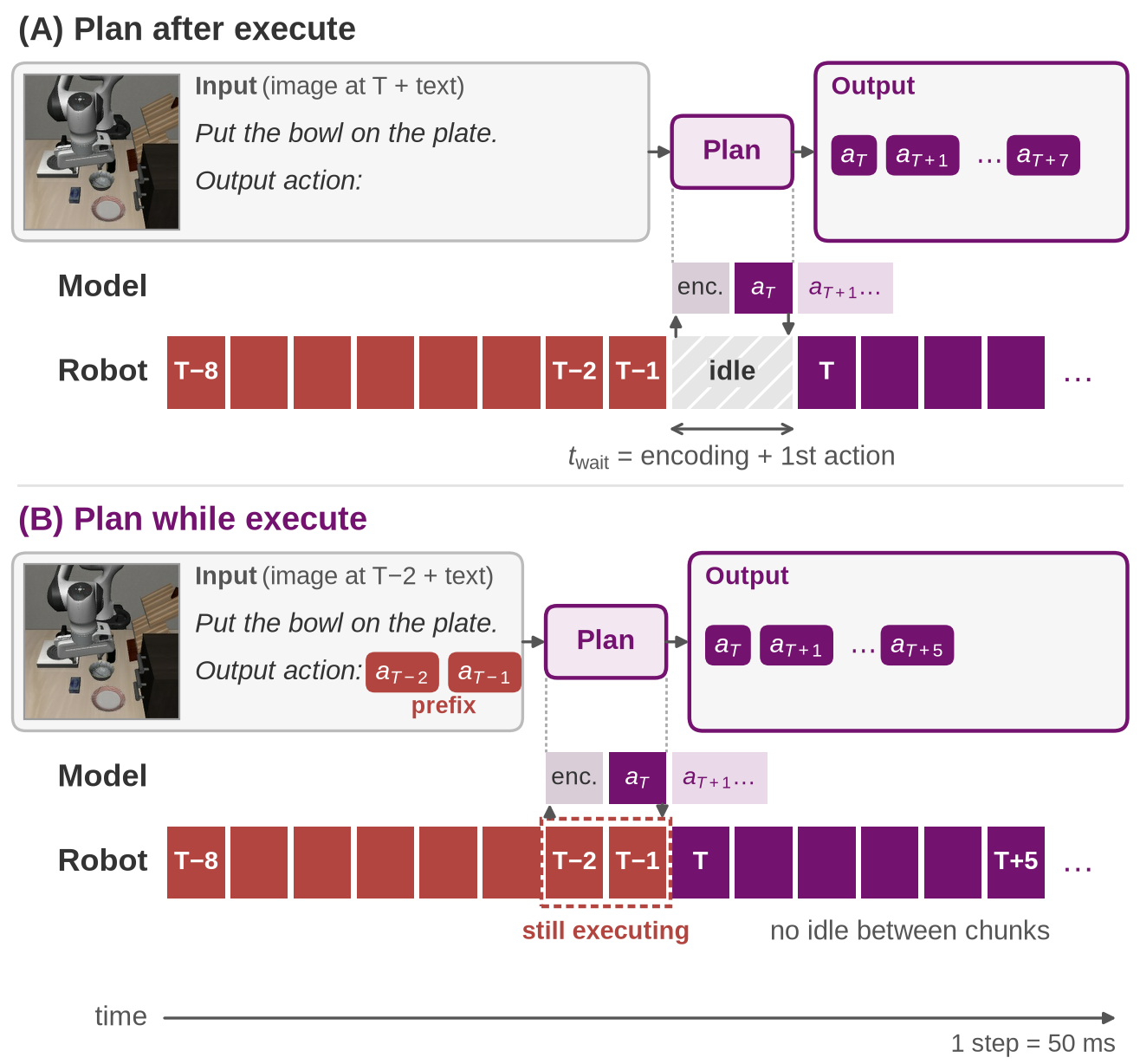}
    \caption{\textbf{Plan-while-execute strategy for fully removing robot idle time.} The per-chunk robot idle time for ``plan-after-execute" includes the input encoding time and the time for decoding the first action step. Instead of starting the current action chunk planning after the previous chunk is fully executed, we overlap several steps (2 in here) of action execution and planning, so that the robot idle time is fully hidden in the overlapped steps.}
    \label{fig:action_overlap}
\end{figure}

\subsection{Remove Robot Idle Time}~\label{sec:real_time}
\methodname\ can achieve real-time speed simply using standard LLM inference acceleration techniques. In practice, we apply lossless acceleration such as vLLM~\citep{kwon2025vllm}, streaming (execute actions without waiting for the whole chunk to be fully generated), and DFlash~\citep{gloeckle2024better}. These techniques already reduce the per-chunk robot idle time to less than 100ms, achieving a 15Hz control rate in practice. 

The remaining wait time is mainly the input encoding and the first action decoding time, which can be fully removed by our \emph{plan-while-execute} strategy. As shown in Fig.~\ref{fig:action_overlap}, instead of planning for steps T to T+7 after executing steps T-8 to T-1, we plan for steps T to T+5 while steps T-2 and T-1 in the last action chunk are still executing. During plan-while-execute, we feed the images at time step T-2, and add the planned T-2 and T-1 step actions to the output prefix when planning for steps T to T+5. In this way, the planning is forced to be compatible with the on-going actions at T-2 and T-1. Interestingly, plan-while-execute not only fully removes robot idle time, achieving max control speed across benchmarks and embodiments, with small finetuning on the corresponding format data, it also sometimes improves model accuracy.

\section{Experiments}~\label{sec:exp}

\noindent\textbf{Implementation} Unless otherwise stated, we use Qwen3.5-4B~\citep{yang2025qwen3} as the main VLM backbone. We follow~\citep{community2026starvla} to train and evaluate \methodname\ separately on LIBERO~\citep{liu2023libero}, RoboTwin2.0~\citep{chen2025robotwin} and RoboCasa-GR1~\citep{nasiriany2024robocasa}. No co-training or robot pre-training is applied. For LIBERO, we predict the end-effector pose change. For RoboTwin and RoboCasa-GR1 we predict the joint angle change. This allows us to verify the practicality of \methodname\ on various types robots and control commands. We report results for both the \emph{plan-after-execute} and \emph{plan-while-execute} versions mentioned in Fig.~\ref{fig:action_overlap}. To maximize the performance of \emph{plan-while-execute}, we initialize the model from the \emph{plan-after-execute} version, and finetune with corresponding formatting data with 0.3x of the original training budget. 

\begin{table}[t]
  \centering
  \caption{\centering \textbf{Hyper-parameters for training our plan-after-execute models.}}
  \label{tab:hyper-param}
   \resizebox{.6\columnwidth}{!}{%
    \begin{tabular}{lccc}
    \toprule
    Hyper-parameters & LIBERO & RoboTwin 2.0 & RoboCasa-GR1 \\
    \midrule
    Learning rate & 2.5e-4 & 1e-4 & 2.5e-5 \\
    Batch size & 384 & 64 & 256 \\
    Training steps (epochs)    & 5000 (7) & 95000 (1) & 23516 (1) \\
    RDP threshold $\tau$    & 25mm/12.5$^\circ$ & 1$^\circ$ & 8$^\circ$ \\
    2 step input intervals    & 0.2s & 2.0s & 0.2s \\
    \bottomrule
  \end{tabular}}
\end{table}

\begin{table}[t]
  \centering
  \caption{\textbf{Hyper-parameters for training our plan-while-execute models.} The unlisted hyper-parameters are the same as in Table~\ref{tab:hyper-param2}.}
  \label{tab:hyper-param2}
   \resizebox{.6\columnwidth}{!}{%
    \begin{tabular}{lccc}
    \toprule
    Hyper-parameters & LIBERO & RoboTwin 2.0 & RoboCasa-GR1 \\
    \midrule
    Learning rate & 1.25e-4 & 2e-5 & 2.5e-5 \\
    Training steps    & 3000 & 28500 & 7055 \\
    \bottomrule
  \end{tabular}}
\end{table}

The evaluation on each benchmark follows the standard in existing VLAs~\citep{community2026starvla}. Our training hyper-parameters also mostly follow standard VLM SFT, we use the Muon optimizer~\citep{liu2025muon}, a cosine learning rate schedule with 0.1 warmup ratio, Bfloat 16, Flash Attention 2, FSDP2. The training is mostly done with 4-8 GB300 GPUs. Table~\ref{tab:hyper-param} and~\ref{tab:hyper-param2} report the dataset specific hyper-parameters for training our plan-after-execute and plan-while-execute models respectively.  

Similar to the LIBERO format, the action prompt format in RoboTwin 2.0 and RoboCasa-GR1 follows the pattern of ``$\triangle$t $|$ left arm command $|$ right arm command ; " per RDP key action. For example, if the output is ``17 $|$ = $|$ 0 -1 -4 9 2 -2 close", it means that after 17 steps, the left arm stays unchanged, while the right arm joints 1-6 changed by (0, -1, -4 9, 2, -2) degrees from now, and the right gripper closes after 17 steps.

\newcommand{\gr}[1]{\textcolor{gray}{#1}}

\begin{table}[!htb]
  \centering
  \caption{\textbf{Results on LIBERO}. OFT + our backbone applies StarVLA recipe to the same backbone as \methodname, while OFT + our setting uses both the same backbone and the 2 time-step visual inputs. Ours (0.8B) uses Qwen3.5-0.8B as the backbone, which is the same as EASG for fair comparison. VLA-0 and VLA-0 + AE refer to VLA-0 without and with action ensembling respectively. Without complex augmentations or VLM architecture change, \methodname\ performs much better than previous VLM-based approaches, and for the first time out-performs VLAs with similar or more training budgets.}
  \label{tab:libero}
  \newcommand{\backbone}[1]{{\scriptsize\color{gray}(#1)}}
  \newcommand{\tablewidth}{.8\linewidth} 
  \setlength{\tabcolsep}{6pt}             
  \renewcommand{\arraystretch}{1.0}       
  \resizebox{\tablewidth}{!}{%
  \begin{tabular}{l c | ccccc}
    \toprule
    \textbf{Model} & \textbf{Pretrain} & \textbf{Spatial} & \textbf{Object} & \textbf{Goal} & \textbf{Long} & \textbf{Avg} \\
    \midrule
    & & \multicolumn{5}{c}{\textbf{VLAs}} \\
    \midrule
    \gr{$\pi_{0.5}$} & \gr{Yes} & \gr{98.8} & \gr{98.2} & \gr{98.0} & \gr{92.4} & \gr{96.9} \\
\gr{OpenVLA-OFT~\citep{kim2025oft}} & \gr{Yes} & \gr{97.6} & \gr{98.4} & \gr{97.9} & \gr{94.5} & \gr{97.1} \\
\gr{MolmoAct2~\citep{fang2026molmoact2}} & \gr{Yes} & \gr{97.8} & \gr{100.0} & \gr{97.8} & \gr{93.2} & \gr{97.2} \\
\gr{Qwen-VLA~\citep{wang2026qwen}} & \gr{Yes} & \gr{-} & \gr{-} & \gr{-} & \gr{-} & \gr{97.9} \\
\gr{UCAG-P~\citep{team2026one}} & \gr{Yes} & \gr{98.8} & \gr{98.6} & \gr{99.2} & \gr{96.4} & \gr{98.3} \\
    StarVLA-$\pi$~\citep{community2026starvla}             & No & 98.8 & 99.6 & 95.8 & 88.4 & 95.7 \\
    StarVLA-OFT~\citep{community2026starvla}             & No & 97.8 & 98.6 & 96.2 & 93.8 & 96.6 \\
    OFT + our backbone & No & 98.8 & 99.8 & 97.8 & 94.6 & 97.8 \\
    OFT + our setting & No & 99.0 & 100.0 & 98.4 & 95.8 & 98.3 \\
    \midrule
    & & \multicolumn{5}{c}{\textbf{VLMs}} \\
    \midrule
    EASG~\citep{yi2026vlms}                &  No  & 92.5   & 93.8   & 83.1   & 63.7   & 83.3 \\
    VLA-0~\citep{goyal2025vla}                  & No & 94.0   & 97.0   & 92.8   & 84.0   & 92.0 \\
    VLA-0 + AE~\citep{goyal2025vla}  & No & 97.0   & 97.8   & 96.2   & 87.6   & 94.7 \\
     \rowcolor{blue!8} \textbf{Ours (0.8B)}                   & No & 98.8   & 99.6   & 98.6   & 95.4   & 98.1 \\
     \rowcolor{blue!8} \textbf{Ours}                       & No & 99.6   & 100.0   & 98.2   & 98.6   & 99.1 \\
     \rowcolor{blue!8} \textbf{Ours (Plan-while-execute)}                       & No & 99.0   & 99.8   & 99.4   & 98.0   & 99.1 \\
    \bottomrule
  \end{tabular}
  }
\end{table}

\begin{table}[!htb]
  \centering
  \caption{\textbf{Results on RoboTwin 2.0 and RoboCasa-GR1.} \methodname\ also out-performs SOTA VLAs on RoboTwin 2.0 and RoboCasa-GR1, sometimes by a large margin. These results together with the one on LIBERO, verifies the general applicability of \methodname\ to diverse robot embodiments and command types.}
  \label{tab:robotwin_robocasa}
  \newcommand{\ph}{--} 
  \newcommand{\tablewidth}{.7\linewidth} 
  \setlength{\tabcolsep}{6pt}             
  \renewcommand{\arraystretch}{1.0}       
  \resizebox{\tablewidth}{!}{%
  \begin{tabular}{l c | cc c}
    \toprule
    \multirow{2}{*}{\textbf{Model}}
      & \multirow{2}{*}{\textbf{Pretrain}}
      & \multicolumn{2}{c}{\textbf{RoboTwin 2.0}} & \multirow{2}{*}{\textbf{RoboCasa-GR1}} \\
    \cmidrule(lr){3-4}
 &  & clean & random & \\
    \midrule
    & & \multicolumn{3}{c}{\textbf{VLAs}} \\
    \midrule
    \gr{$\pi_{0.5}$} & \gr{Yes} & \gr{82.7} & \gr{76.8} & \gr{37.0} \\
\gr{Qwen-VLA}~\citep{kim2024openvla} & \gr{Yes} & \gr{86.1} & \gr{87.2} & \gr{56.7} \\
\gr{VLAct-OFT}~\citep{yang2026beyond} & \gr{Yes} & \gr{92.5} & \gr{90.8} & \gr{54.0} \\
\gr{UCAG-P}~\citep{team2026one} & \gr{Yes} & \gr{88.7} & \gr{89.2} & \gr{62.0} \\
    StarVLA-$\pi$~\citep{community2026starvla}      &  No   & 88.1 & 88.8 & 43.9 \\
    StarVLA-OFT~\citep{community2026starvla}        &  No   & 88.2 & 88.3 & 48.8 \\
    OFT + our setting        &  No   & 88.3 & 88.1 & 51.2 \\
    \midrule
    & & \multicolumn{3}{c}{\textbf{VLMs}} \\
    \midrule
    \rowcolor{blue!8}
    \textbf{Ours}       &  No  & 88.2 & 88.0 & 58.5 \\
    \rowcolor{blue!8}
    \textbf{Ours (Plan-while-execute)}       &  No  & 89.3 & 88.4 & 61.0 \\
    \bottomrule
  \end{tabular}%
  }
\end{table}

\begin{figure*}[!htb]
\centering
    \includegraphics[width=\linewidth]{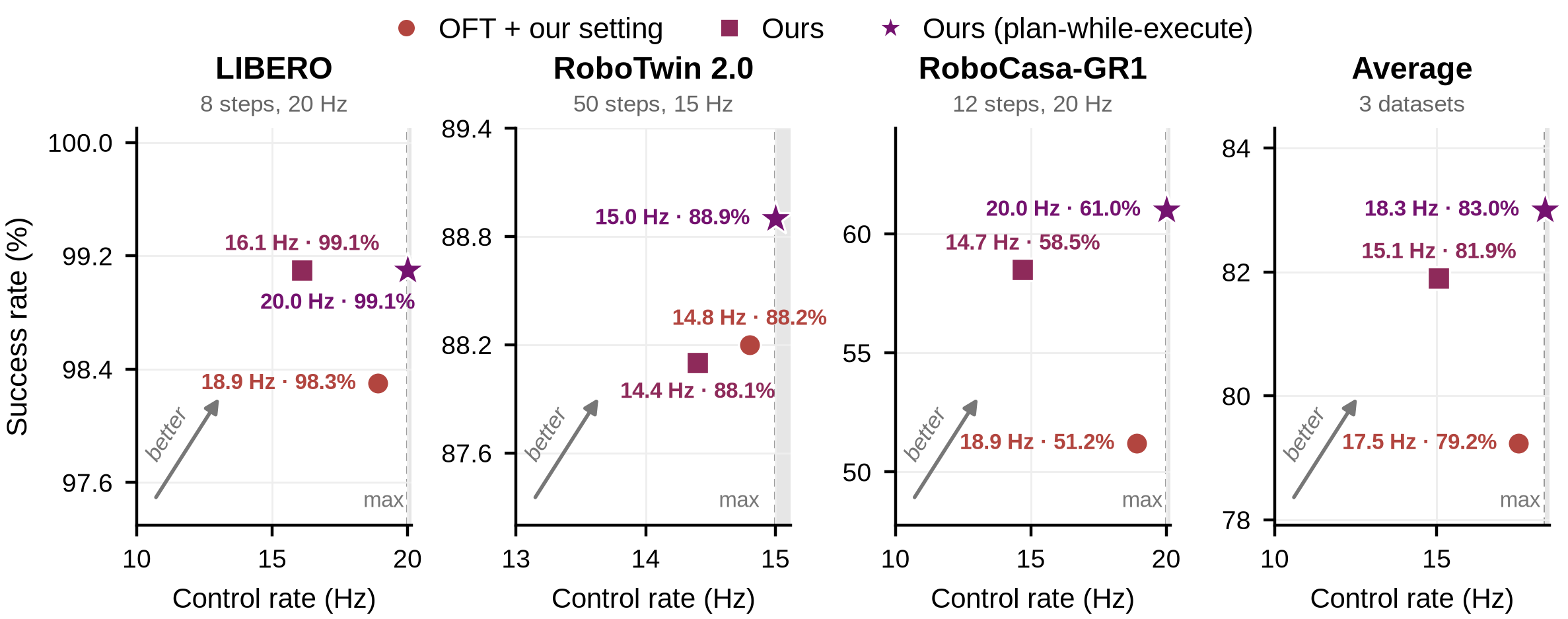}
    \caption{\textbf{\methodname\ vs OFT-style VLAs on success rates and speed.} The comparison is done on 1 H100 GPU, where OFT also uses vLLM for LLM decoding for fair comparison. \methodname\ achieves real-time control speed of around 15Hz on all 3 benchmarks already without plan-while-execute. It also out-performs the VLA baseline in terms of success rates. Applying plan-while-execute fully removes the robot idle time, achieving the maximum control rate for all three benchmarks, and improves model success rates as well.}
    \label{fig:speed_vs_OFT}
\end{figure*}

\subsection{Main Result}~\label{sec:main_result}
As shown in Table~\ref{tab:libero}, \methodname\ out-performs existing VLM baselines~\citep{yi2026vlms, goyal2025vla} by a large margin. With the same per chunk decoding, improving the best VLM result on LIBERO from 94.7\% to 99.1\%, surpassing SOTA VLAs with the same backbone, training data and 2 time-step visual inputs (OFT + our setting). Before \methodname, even with ensemble prediction, which requires heavy every-step re-plan, VLA-0 still under-performs main-stream VLAs. This gap is much bigger without ensemble prediction (92\% vs 97+\% in SOTA VLAs). We also train a 0.8B model which uses the same backbone as the concurrent work EASG and achieves a significantly higher success rate (98.1\% vs 83.3\%). 

Table~\ref{tab:robotwin_robocasa} shows further results on RoboTwin2.0 and RoboCasa-GR1. The trend is similar, where \methodname\ (plan-while-execute) achieves 89.3\%, 88.4\% and 61.0\% success rates respectively on RoboTwin 2.0 clean, RoboTwin 2.0 random and Robocasa-GR1, out-performing OFT + our setting sometimes by a large margin (51.2\% to 61\% on Robocasa-GR1). Interestingly, \methodname\ even surpasses the accuracy of some models with large scale robot pre/co-training, such as Qwen-VLA and Pi0.5.

Fig.~\ref{fig:speed_vs_OFT} compares the speed and accuracy of \methodname\ and OFT-based VLAs. For fair speed comparison, we also enable vLLM for OFT models. We show two \methodname\ versions mentioned in Fig.~\ref{fig:action_overlap}. It is clear that the plan-while-execute version locates at the Pareto front across all datasets, while the plan-after-execute version also has a higher accuracy than OFT and a reasonable control rate of about 15Hz.
 
\begin{figure}[t]
\centering
    \includegraphics[width=.7\linewidth]{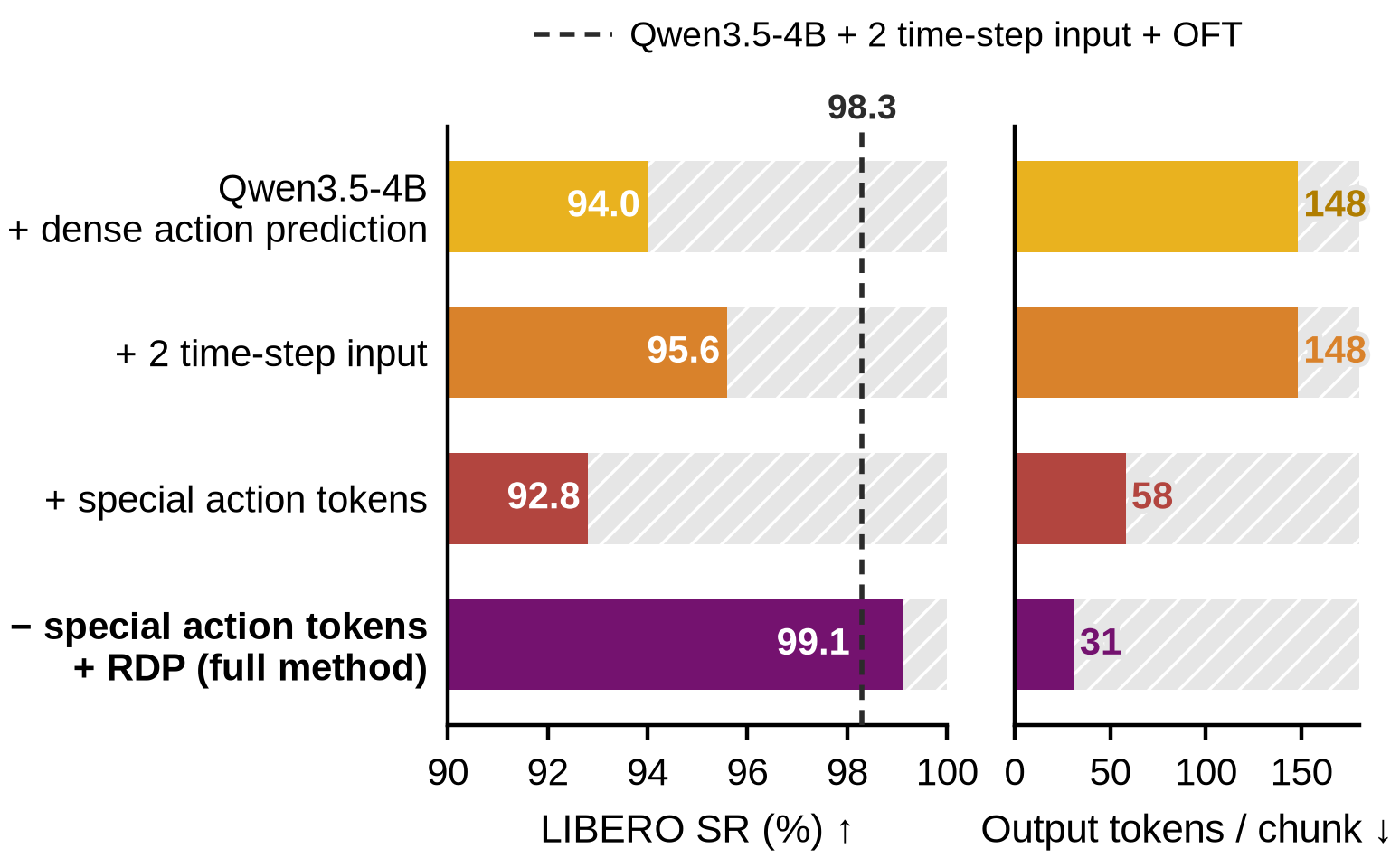}
    \caption{\textbf{Effect of \methodname\ design to the accuracy and output length.} Both 2 time-step inputs and RDP sparse action representation improves the model accuracy by a large margin. RDP further reduces the output length by roughly 5x. On the other hand, though using special action tokens (on top of the 2 time-step input) can reduce the output length since 1 integer does not need to be represented by multiple digit tokens, it reduces the accuracy of the model heavily.}
    \label{fig:analysis_acc}
\end{figure}

\begin{figure*}[!htb]
    \centering
    \includegraphics[width=\linewidth]{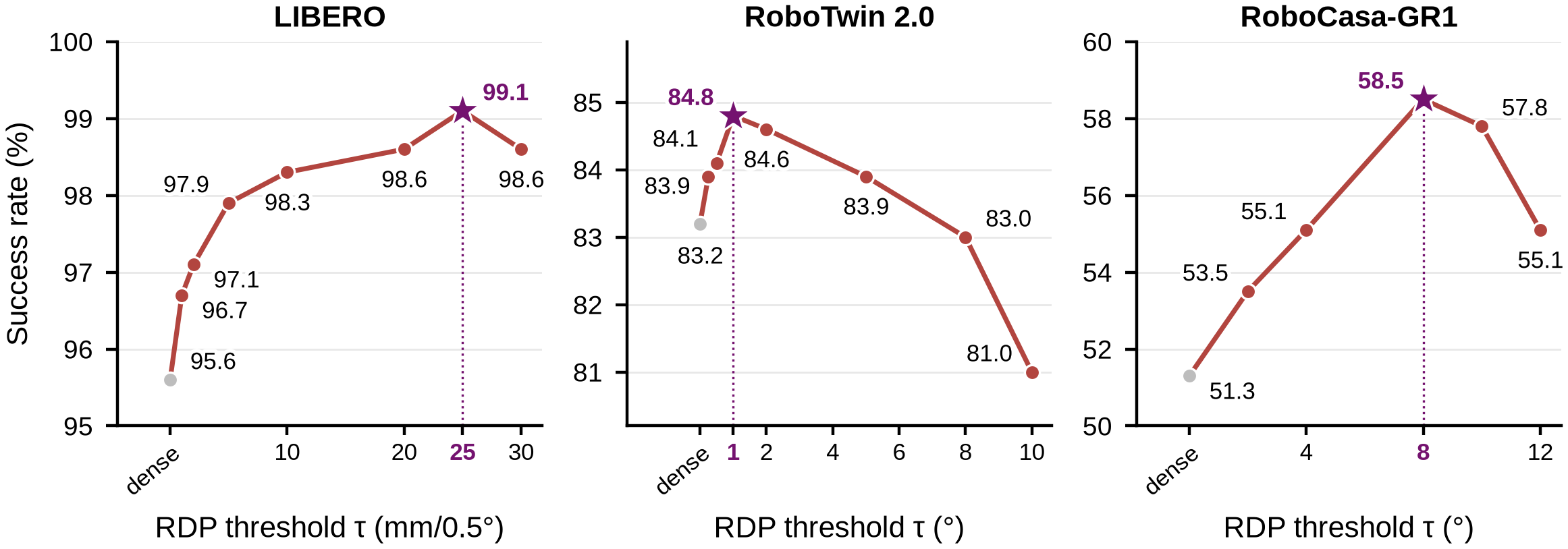}
    \caption{\textbf{Effect of the RDP threshold $\tau$.} For RoboTwin 2.0, we use 1/4 of the full training budget for quick analysis. For all three datasets, increasing $\tau$ consistently improves the model performance until the optimal point. Combining with the special action token result in Fig.~\ref{fig:analysis_acc} which reduces the output token length yet does not improve the success rate, we can see that the benefit of sparse RDP actions does not lie in the pure reduction of the output sequence length, but more on filtering task-irrelevant details during model training.}
    \label{fig:analysis_tolerance}
\end{figure*}

Combining the accuracy and speed results, we show for the first time that even system one robot control can be solved by simple text + VLMs. Many complex designs widely adopted in previous methods, including the special action tokens/heads/experts in VLAs, and complex data/label augmentations in other VLM-based approaches, are not necessary conditions to achieve SOTA.

\begin{figure}[!htb]
    \centering
    \includegraphics[width=.6\linewidth]{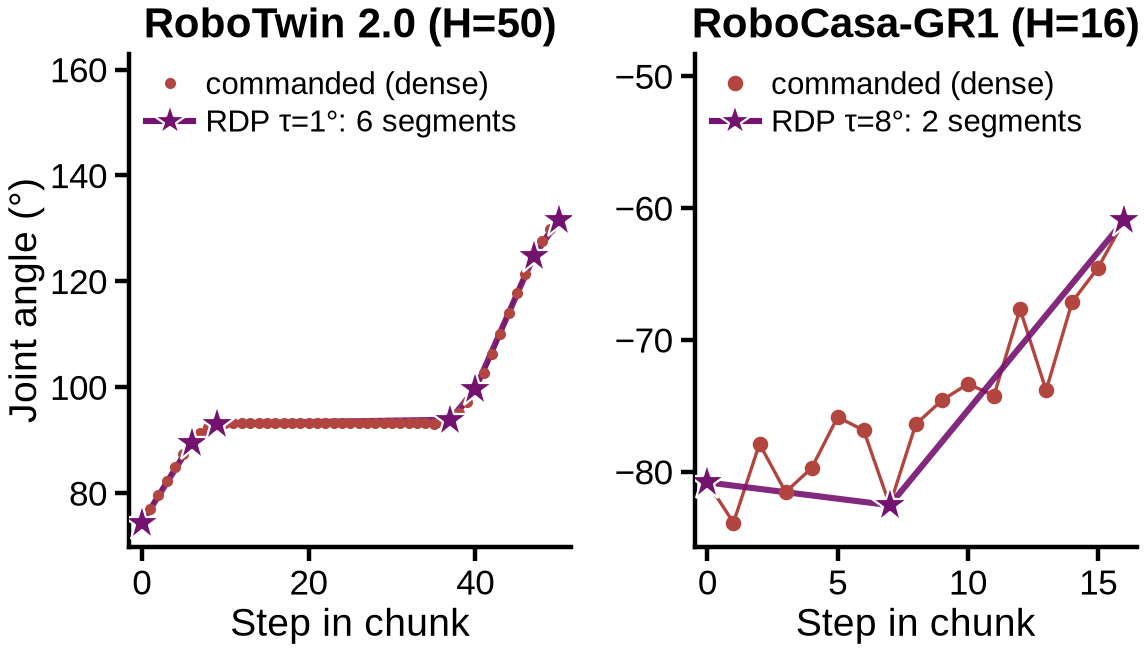}
    \caption{\textbf{RDP trajectory visualization.} We show on both RoboTwin 2.0 and RoboCasa-GR1 a real one-chunk example of RDP and the original action trajectory. We pick one joint of the robot for simplicity. Depending on the dataset, RDP can filter 2 types of task irrelevant details: 1) the exact location of each dense action point, as shown on the left, 2) action noise introduced by jittered joints, as shown on the right. This allows the model training to focus on the key actions that truly leads to the task completion.}
    \label{fig:RDP_example}
\end{figure}

\begin{figure*}[!htb]
    \centering
    \includegraphics[width=\linewidth]{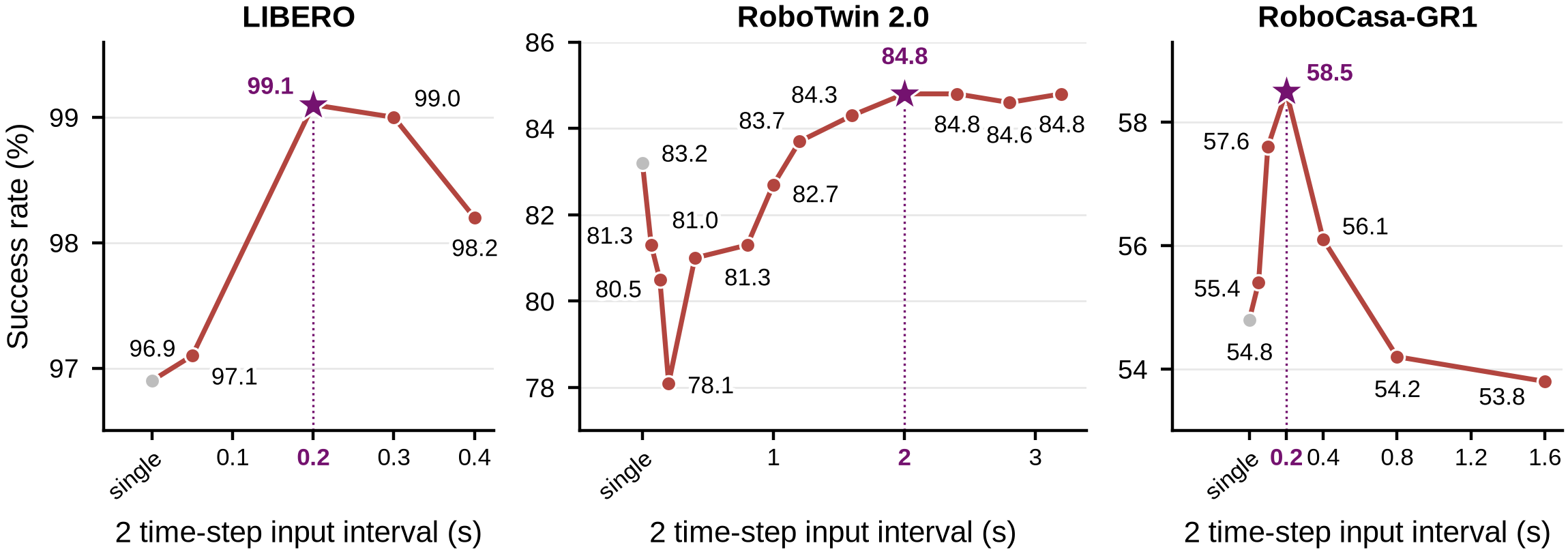}
    \caption{\textbf{Effect of the 2 time-step historical frame interval.} For RoboTwin 2.0, we use 1/4 of the full training budget for quick analysis. Interestingly, though having 2 time-step inputs consistently outperforms single frame on all three datasets, the success rate does not always follow an increase-then-decrease pattern when the interval increases. On RoboTwin 2.0 the success rate first decreases and then increases and stabilizes after 2.0s.}
    \label{fig:analysis_interval}
\end{figure*}

\subsection{Analysis}~\label{sec:analysis}
We perform detailed analysis on \methodname\ to understand its behavior. For simplicity, we use the plan-after-execute version in the experiments and report the average of clean and random in RoboTwin 2.0 results.

\begin{finding}[label=find:scale]
Both 2 time-step inputs and RDP action representation benefit robot learning with text.
\end{finding}

To understand how each design choice affects \methodname, we show in Fig.~\ref{fig:analysis_acc} the accuracy and the output token length with different components gradually added/removed. Without our RDP action representation and 2 time-step inputs, text-based robot learning only achieves a 94.0\% success rate, which is far behind the OFT-based VLA. Adding 2 time-step inputs, the success rate improves to 95.6\%. Compared with \emph{OFT + our backbone} and \emph{OFT + our setting} in Table~\ref{tab:libero}, we can see that VLAs benefit less from extra historical frames. And with our full method, i.e., adding RDP actio representation, the success rates surpasses the OFT-based VLA and reaches 99.1\%. Meanwhile, adding RDP reduces the output sequence length by about 5x. 

\begin{finding}[label=find:scale]
Special action tokens hurt robot learning. 
\end{finding}

Interestingly, as shown in Fig.~\ref{fig:analysis_acc}, using special action tokens (1 token per action bin) also reduces the output sequence length significantly, since Qwen3.5 uses 1 token to represent each digit in an integer. However, unlike RDP, it reduces the success rate from 95.6\% to 92.8\%. This not only proves the advantage of using plain text tokens with corresponding meanings in the output, but also shows that the bottleneck of text-based robot learning does not lie in the output sequence length.

\begin{finding}[label=find:scale]
The benefit of RDP does not come from reduced output length, but from removing task-irrelevant details.
\end{finding}

Fig.~\ref{fig:analysis_tolerance} analyzes the success rate of \methodname\ under different RDP thresholds $\tau$. We observe a consistent behavior across all 3 benchmarks that increasing $\tau$ steadily improves the model accuracy before an optimal value. Combining this result with the special action token result mentioned above, it is clear that the benefit of RDP does not come from reducing the output length, but more from simplifying model training with task-irrelevant details filtered.

Fig.~\ref{fig:RDP_example} further shows example RDP trajectories to understand what kind of task-irrelevant details RDP effectively filters during training. For datasets containing smooth trajectories, such as RoboTwin 2.0, RDP can avoid modeling the exact locations of each dense action point, and focus on the key actions that truly leads to the task completion. For example, the key to reach an object is the actual direction, distance and the time to reach the point. How the sampled trajectory points look like between the start and end point is not important. Some datasets like RoboCasa-GR1 can also contain noisy trajectories, where small jitters exist in dense action labels. In this case, RDP can also remove the noisy training signal, which is beneficial for text supervision.

\begin{finding}[label=find:scale]
Some datasets can have multiple local optima for the 2 time-step visual input interval.
\end{finding}

Fig.~\ref{fig:analysis_interval} analyzes the success rate of \methodname\ under different 2 time-step visual input intervals. Interestingly, unlike in the RDP threshold, the success rate does not always increase and then decrease with the 2 time-step interval. On RoboTwin 2.0, the success rate actually first decreases and than increases until it stabilizes after 2s. 

\begin{table}[t]
  \centering
  \small
  \begin{tabularx}{.6\linewidth}{@{}Xc@{}}
    \toprule
    Augmentation & Success rate on LIBERO (\%) \\
    \midrule
    Image tile        & 99.1 \\
    Action label mask & 98.8 \\
    Color jitter      & 99.0 \\
    None (Ours)             & 99.1 \\
    \bottomrule
  \end{tabularx}
  \caption{\textbf{Effect of data augmentation on LIBERO success rate.} We follow the same setting in~\cite{goyal2025vla} for the 3 types of augmentations. Adding complex data/label augmentations does not provide obvious benefit.}
  \label{tab:augmentation}
\end{table}

\begin{finding}[label=find:scale]
Robot learning with text does not need complex data/label augmentations.
\end{finding}

Unlike \methodname, existing text-based robot learning approaches~\citep{goyal2025vla, yi2026vlms} rely on complex data/label augmentations. As show in Table~\ref{tab:augmentation}, the success rate of \methodname\ remains similar with or without 1) color jitter, 2) action label masking and 3) tiled images, which the key of~\citep{goyal2025vla}. 

\begin{finding}[label=find:scale]
The improved success rate of plan-while-execute does not come from longer training.
\end{finding}

As shown in Table~\ref{tab:robotwin_robocasa}, our plan-while-execute model improves the success rate of the plan-after-execute model from 58.5\% to 61.0\%. To see whether such improvement comes from a prolonged training or planning mode change, we also finetune the same checkpoint with the same setting as plan-while-execute, except the data is for plan-after-execute. As shown in Table~\ref{tab:plan_while_execute}, the resulting model accuracy is 57.0\%, which is even worse than without fintuning. Therefore, the extra accuracy improvement of plan-while-execute comes from the change of the training data and prediction mode, not the extra model training.

\begin{table}[t]
  \centering
  \small
  \begin{tabularx}{.6\linewidth}{@{}Xc@{}}
    \toprule
    Method & Success Rate on RoboCasa-GR1 \\
    \midrule
    Ours & 58.5\%    \\
    Ours + extra training & 57.0\% \\
    Ours (PWE, finetuned) & 61.0\% \\
    Ours (PWE, scratch) & 60.5\% \\
    \bottomrule
  \end{tabularx}
  \caption{\textbf{Effect of plan-while-execute to success rates.} PWE refers to the plan-while-execute version of \methodname. To verify whether the performance improvement of plan-while-execute comes from extra finetuning on top of our plan-after-execute models, we also finetune the plan-after-execute model with the same setup as plan-while-execute version but use the plan-after-execute data. The result shows no performance gain with extra finetuning only, suggesting that the extra performance gain is from the training data and prediction mode change. We also compare two PWE models one finetuned from our plan-after-execute model, the other directly trained from scratch. The success rate remains similar.}
  \label{tab:plan_while_execute}
\end{table}

\begin{finding}[label=find:scale]
Training plan-while-execute model from scratch achieves similar success rates.
\end{finding}

Table~\ref{tab:robotwin_robocasa}, also compares the performance of training plan-while-execute model from scratch, i.e., without initializing from our plan-after-execute model. The success rate remains similar.

\begin{figure}[t]
    \centering
    \includegraphics[width=.7\linewidth]{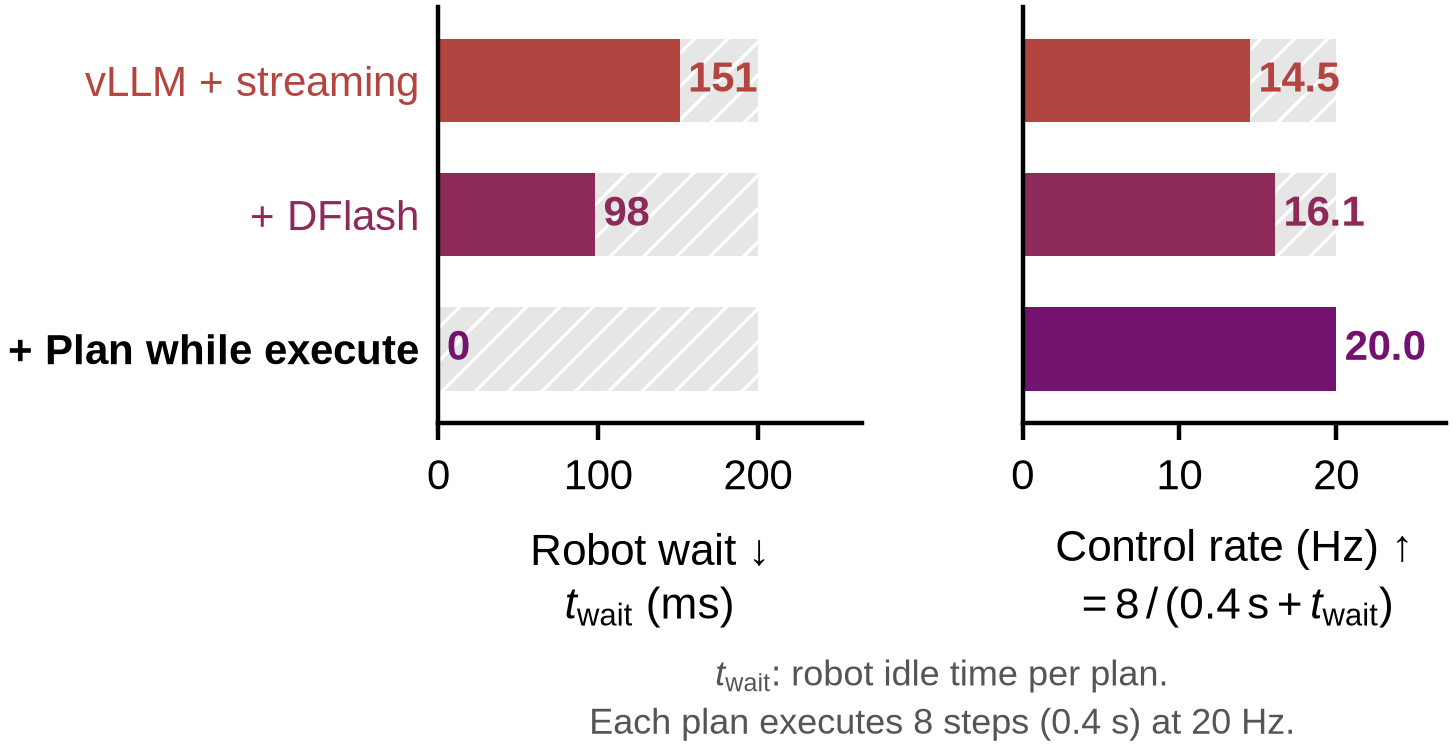}
    \caption{\textbf{Speed optimization.} Adding lossless LLM inference accelerations such as vLLM, streaming and DFlash already reduces the robot idle time during planning to less than 100ms, achieving a control rate of 16.1Hz on LIBERO. Adding our plan-while-execute strategy further removes the remaining robot idle time, achieving the max control rate of 20Hz.}
    \label{fig:speed_optimization}

\end{figure}

\begin{finding}[label=find:scale]
Text-based robot learning converges faster than VLAs.
\end{finding}

As mentioned in Table~\ref{tab:hyper-param}, we train \methodname\ respectively for 7, 1 and 1 epoch(s) on LIBERO, RoboTwin 2.0 and RoboCasa-GR1. These training budgets are sufficient for the model to converge while not overfitting the data. Compared to \methodname, SOTA VLAs often requires much longer training, e.g., StarVLA training requires around 23, 4.4, 4.3 epochs on LIBERO, RoboTwin 2.0 and RoboCasa-GR1 to fully converge. We conjecture that this is due to VLAs require to train the action heads/experts from scratch, which requires more efforts than directly finetuning the VLM where all model components have been pre-trained.

\noindent\textbf{Speed Analysis} Fig.~\ref{fig:speed_optimization} shows the effect of different speed optimizations to \methodname. vLLM + streaming already achieves a 14.5Hz control speed and a reasonable robot idle time per chunk of 151ms. With DFlash, this time reduces further to 98ms. Adding plan-while-execute strategy successfully removes all remaining robot idle time, achieving the maximum control rate of 20Hz.

\section{Conclusion}

We propose \methodname, a simple method for robot learning with text outputs and standard VLMs. The main contribution of \methodname\ are: 1) The sparse RDP action representation to simplify training while significantly reducing the output length. 2) 2 time-step visual inputs to improve the accuracy of text-based robot learning. 3) A plan-while-execute strategy to fully remove robot planning idle time while improving success rates. With standard VLA single dataset training and evaluation protocals, \methodname consistently and significantly out-performing SOTA VLAs with similar or more training budgets. Compared to existing VLM-based methods, \methodname\ does not require closed-source models, complex data/label augmentations, and agentic frameworks. We hope our study can motivate the community to re-think what is (not) necessary for robot learning.

\clearpage
\newpage
\bibliographystyle{assets/plainnat}
\bibliography{main}

\end{document}